\documentclass[letterpaper]{article} 
\usepackage[preprint]{aaai2027}  
\usepackage[hyphens]{url}  
\usepackage{graphicx} 
\usepackage{natbib}  
\usepackage{caption} 
\newcommand{\takeaway}[1]{\par\noindent\textbf{$\triangleright$ \textit{Takeaway.}} #1}
\usepackage{algorithm}
\usepackage{algorithmic}

\usepackage{newfloat}
\usepackage{listings}
\DeclareCaptionStyle{ruled}{labelfont=normalfont,labelsep=colon,strut=off} 
\floatstyle{ruled}
\newfloat{listing}{tb}{lst}{}
\floatname{listing}{Listing}

\usepackage{booktabs}
\usepackage{multirow}
\usepackage{amsmath,amssymb}
\usepackage{pifont}
\title{Not Every ROI Is Reliable Evidence: Graph-Guided Counterfactual Calibration for Medical Hallucination Mitigation in Multimodal Large Language Models}
\author{
    Rui~Hao\textsuperscript{\rm 1},
    Qiankun~Li\textsuperscript{\rm 3}\corresponding,
    Ying~Chen\textsuperscript{\rm 3},
    Jie~Zhang\textsuperscript{\rm 2},
    Zhigang~Zeng\textsuperscript{\rm 1}\corresponding
}
\affiliations{
    \textsuperscript{\rm 1}School of Artificial Intelligence and Automation, Huazhong University of Science and Technology\\
    \textsuperscript{\rm 2}State Key Laboratory of AI Safety, Institute of Computing Technology, Chinese Academy of Sciences\\
    \textsuperscript{\rm 3}College of Computing and Data Science (CCDS), Nanyang Technological University\\
    ruihao@hust.edu.cn, cs-qiankun.li@ntu.edu.sg, chenying980812@gmail.com, \\
    zhangjie@ict.ac.cn, zgzeng@hust.edu.cn
}

\begin{document}

\maketitle

\begin{abstract}
Multimodal large language models (MLLMs) can generate clinically plausible content that is weakly supported by the image. Existing mitigation methods introduce textual or visual evidence through prompting, calibration, or visual interventions, but such evidence is often coarse, loosely coupled across modalities, and not isolated as a compact anchor for verifying candidate medical claims. We introduce \textbf{Med-GraphCURE}, a training-free framework that constructs graph-guided \textbf{C}ompact and \textbf{U}nified \textbf{R}egion \textbf{E}vidence (CURE) for counterfactual calibration. Med-GraphCURE organizes MedSAM-derived region proposals into a semantic-spatial evidence graph, converts task contexts into Medical Semantic Units, and retrieves a compact Evidence Core for each unit. The selected core is projected into two complementary views: a concise graph prompt that exposes candidate evidence to the MLLMs, and three visual counterfactual branches that remove the core, retain only the core, or perturb its two-dimensional organization. During generation, a confidence-gated decoder activates counterfactual calibration only for high-risk medical tokens and adjusts their logits according to evidence necessity and structure sensitivity. Across four closed-ended benchmarks, Med-GraphCURE improves mean accuracy from 62.0\% to 69.9\%. On open-ended generation, it reduces CHAIR from 19.7\% to 11.9\%, while improving RadGraph from 5.0\% to 10.2\% and RaTEScore from 39.5\% to 50.8\%. Cross-backbone experiments further demonstrate consistent hallucination reduction across different MLLMs. These results establish compact and unified region evidence as an effective training-free interface for grounding and correcting visually unsupported medical generation.
\end{abstract}


\section{Introduction}
\label{sec:introduction}

Medical multimodal large language models (MLLMs) are increasingly used for medical visual question answering and radiology report generation \citep{llavamed2023,miura2021}. Their fluent responses, however, can conceal a critical grounding failure: a clinically plausible statement may be generated without sufficient dependence on the image regions that should support it \citep{Chang2025MedHEval}. In medicine, unsupported findings, laterality, location, or device statements can materially alter clinical interpretation \citep{phrasefc2025}. Recent hallucination benchmarks have therefore made visually unsupported generation measurable in both short-form question answering and long-form report generation \citep{Gu2026MedVH,hallocxr2026}.

\begin{figure}[t]
\centering
\includegraphics[width=\linewidth]{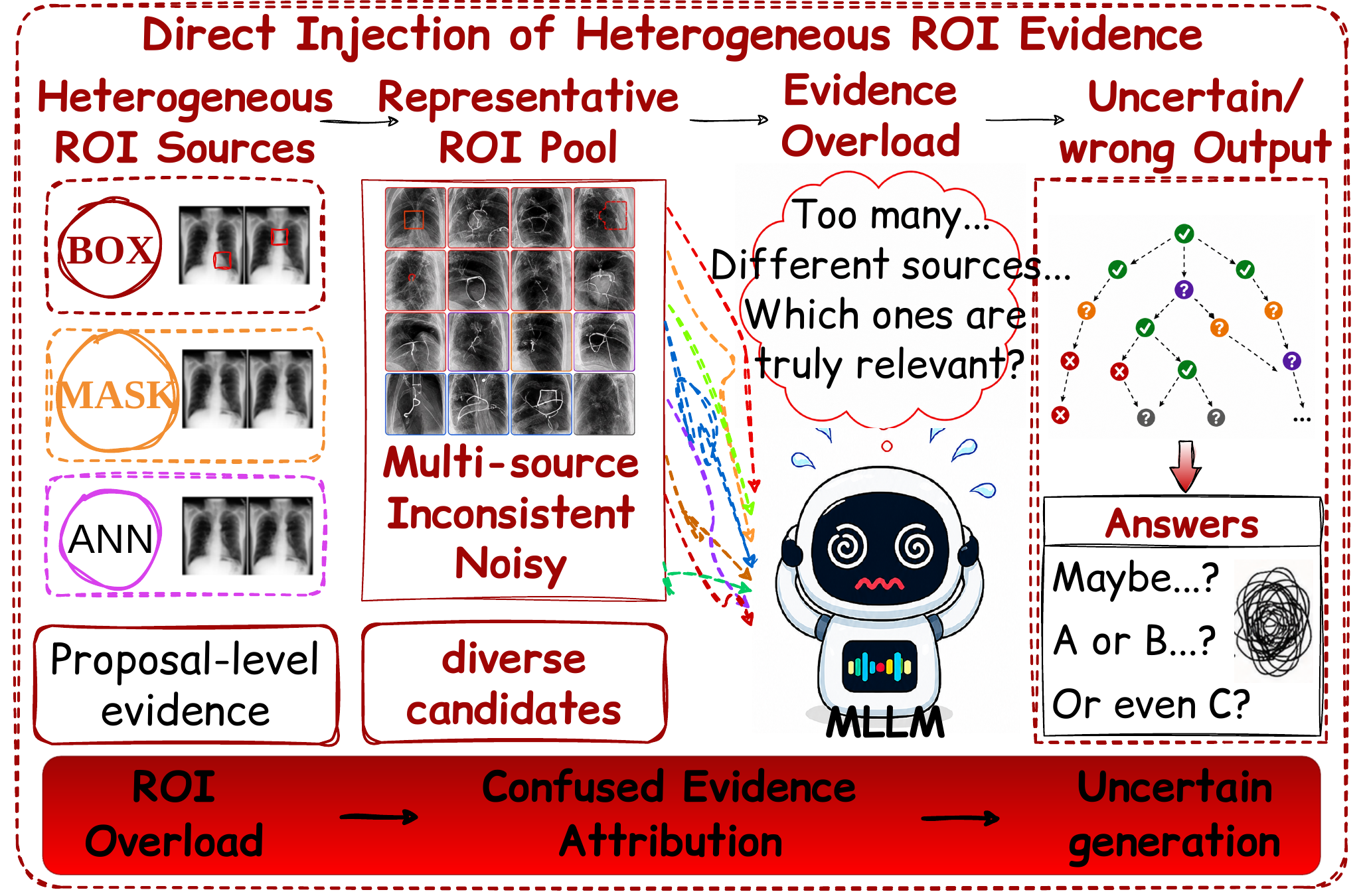}
\caption{
Motivation of Med-GraphCURE. Directly injecting heterogeneous ROI evidence from multi source provides diverse candidate regions. The resulting ROI overload makes evidence attribution ambiguous for MLLMs and can lead to uncertain or incorrect generation.
}
\label{fig:teaser}
\end{figure}

Existing approaches address this problem through instruction tuning, attention alignment, post-hoc verification, and contrastive decoding. Training-based methods can improve grounding but require model updates or additional supervision \citep{a3tune2025,phrasefc2025}. Training-free methods instead probe or calibrate frozen models at inference time through visual contrastive decoding or counter-evidence masking \citep{Leng2024VisualContrastiveDecoding,coev2026}. ROI-guided variants further expose local evidence through textual prompts, visual manipulation, or their combination. However, accessible ROI proposals do not necessarily support the current medical claim \citep{Hao2026SPRG}. As illustrated in Figure~\ref{fig:teaser}, detector-derived boxes, masks, and labels may be imprecise, semantically noisy, or unrelated to the task. Indiscriminately injecting all proposals can introduce conflicting cues and obscure reliable evidence attribution. This motivates a central premise of our work: not every ROI proposal provides reliable evidence. The key challenge is to identify a compact, task-conditioned evidence subset before prompting or visual intervention.

We formulate hallucination mitigation as an \emph{evidence-dependence test} over candidate medical tokens. A candidate token receives stronger support when its probability decreases after relevant regions are removed, when it remains supported by the evidence-only view, and when its preference is sensitive to the spatial organization of those regions. Conversely, a candidate that remains highly probable after evidence removal exhibits weak dependence on selected regions and may instead reflect language priors or unrelated visual cues. Incomplete ROI proposals do not establish the absence of a clinical condition; they only limit the strength with which evidence can be used for calibration.

Based on this principle, we propose \textbf{Med-GraphCURE}, where CURE denotes graph-guided \textbf{C}ompact and \textbf{U}nified \textbf{R}egion \textbf{E}vidence, a training-free framework for hallucination mitigation in medical MLLMs. Med-GraphCURE organizes ROI boxes, masks, and semantic labels into a semantic-spatial evidence graph. It converts the task context into Medical Semantic Units (MSUs) and retrieves a compact, task-conditioned Evidence Core instead of exposing the complete ROI set to the model. The selected core is projected into language space as a concise graph prompt and into image space as ROI-remove, ROI-only, and structure-shuffle counterfactual branches. A confidence-gated decoder activates counterfactual calibration only for high-risk medical candidates and adjusts logits according to evidence-removal invariance, regional necessity, and structure sensitivity. The same inference framework supports closed-ended VQA and open-ended report generation.

The contributions of this paper are summarized as follows:
\begin{itemize}
    \item[\ding{182}] We introduce a unified, training-free local-grounding framework that organizes ROI proposals as a semantic-spatial graph and retrieves a compact, task-conditioned Evidence Core for answerable and reportable MSUs.
    \item[\ding{183}] We project the same Evidence Core into synchronized textual and visual views, enabling controlled tests of whether candidate medical tokens depend on selected regions and their two-dimensional organization.
    \item[\ding{184}] We propose confidence-gated counterfactual calibration that restricts intervention to high-risk medical tokens and treats weak or missing ROI support as insufficient evidence rather than proof of clinical absence.
    \item[\ding{185}] We evaluate Med-GraphCURE on five closed-ended VQA and open-ended report-generation datasets, demonstrating consistent hallucination reduction and robust task performance across MLLM backbones.
\end{itemize}

\section{Related Work}
\label{sec:related-work}

\subsection{Medical MLLMs and Hallucination Benchmarks}

Medical MLLMs extend vision-language generation to biomedical dialogue, VQA, and radiology reporting. LLaVA-Med demonstrates biomedical visual instruction tuning \citep{llavamed2023}, while CheXagent and RadFM extend this direction to chest X-ray interpretation and generalist radiology modeling \citep{Chen2024CheXagent,Wu2025GeneralistRadiologyFoundationModel}. Recent general MLLMs, including Qwen3-VL and InternVL3.5, strengthen visual perception and instruction following in image-language tasks \citep{Bai2025Qwen3VL,Wang2025InternVL35}.

Alongside model development, benchmarks make medical hallucination measurable across task formats. SLAKE, VQA-RAD, IU-Xray, and MIMIC-CXR cover anatomy, measurements, symptoms, and radiological findings \citep{liu2021slake,lau2018vqarad,demner2016iu,johnson2019mimiccxr}. Recent hallucination benchmarks, including MedVH, HalluCXR, MedHallBench, and MedHEval, assess unsupported claims in closed- and open-ended generation \citep{Gu2026MedVH,hallocxr2026,Zuo2025MedHallBench,Chang2025MedHEval}. Collectively, they frame medical hallucination as a grounding failure: plausible language without sufficient local image evidence.

\subsection{Training-Free Hallucination Mitigation}

Training-free mitigation modifies generation at inference time while keeping parameters fixed, avoiding the data construction and retraining required by training-time alignment \citep{Liu2023VisualInstructionTuning,Yu2024RLHFV}. Existing methods contrast original and visually perturbed images (VCD) \citep{Leng2024VisualContrastiveDecoding} or logits from different Transformer layers (DoLa) \citep{Chuang2024DoLa}, and penalize over-trusted visual tokens (OPERA) \citep{Huang2024OPERA}. AVISC calibrates attention to visual evidence \citep{Woo2025AttentionalVisionCalibration}, while M3ID amplifies mutual information with the visual prompt \citep{Favero2024VisualInformationGrounding}. DAMRO adjusts attention-based decoding behavior \citep{Gong2024DAMRO}, and PAI increases reliance on image tokens during generation \citep{Liu2024PayingMoreAttentionToImage}. ROI interfaces further inject evidence textually, visually, jointly, or through routing \citep{rgrg2023,Hao2026SPRG}.

Most training-free methods perturb images, instructions, or attention globally without isolating clinically meaningful local evidence or spatial relations. Med-GraphCURE instead retrieves a compact semantic-spatial Evidence Core for counterfactual calibration, testing whether candidate medical tokens depend on selected visual evidence.

\section{Method}
\label{sec:method}

\begin{figure*}[t]
\centering
\includegraphics[width=\textwidth]{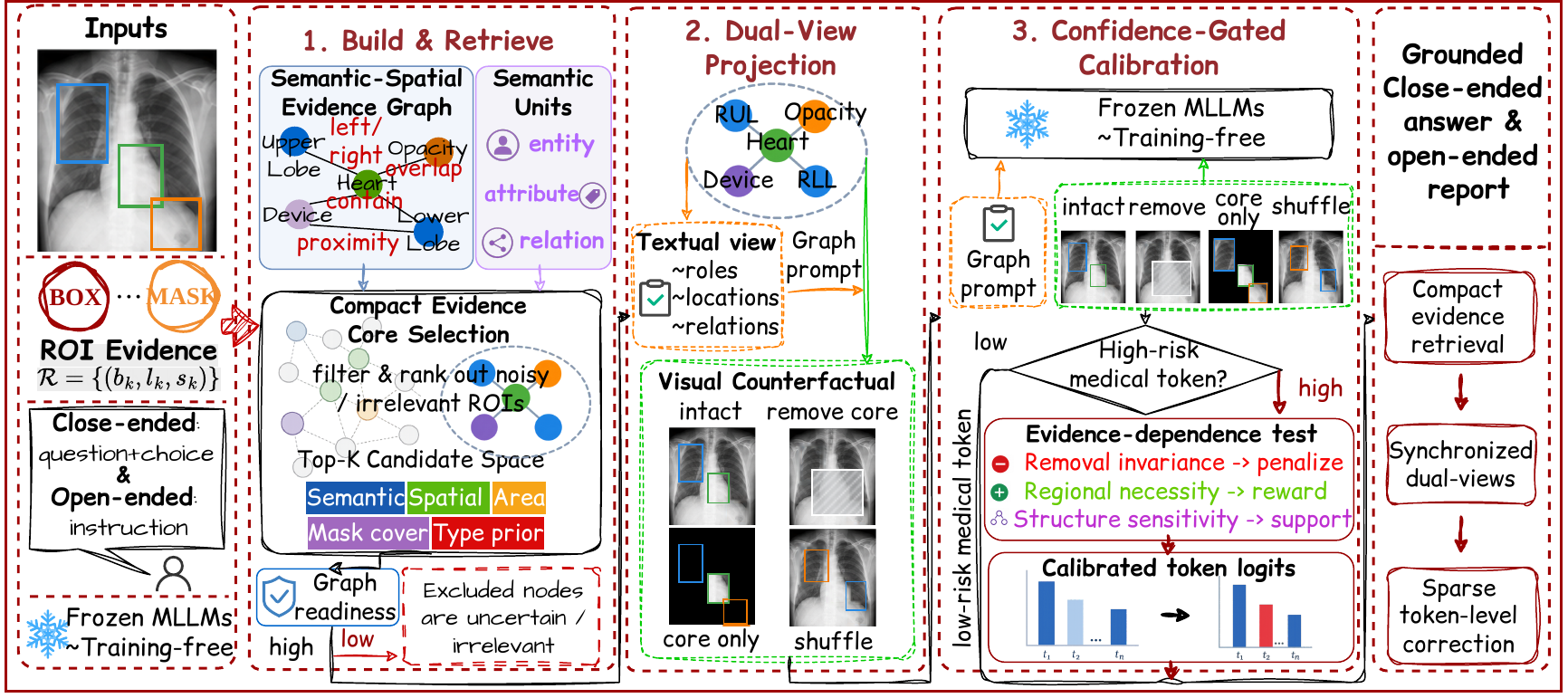}
\caption{
Overview of Med-GraphCURE. Given a medical image and MedSAM-derived ROI proposals, the framework constructs a semantic-spatial graph, parses the task context into Medical Semantic Units, and selects a compact Evidence Core using semantic, spatial, area, mask, and type reliability cues. The selected core is projected into a textual graph prompt and visual counterfactual branches, which are then used by confidence-gated calibration to adjust high-risk medical tokens only when the graph evidence is sufficiently reliable.
}
\label{fig:method-overview}
\end{figure*}

We propose Med-GraphCURE, a training-free framework that grounds medical MLLM generation on compact and reliable ROI evidence, as shown in Figure~\ref{fig:method-overview}. 


\subsection{Problem Formulation}
\label{subsec:overview}

Let $I$ denote a medical image and $\mathcal{R}=\{(b_i,m_i,l_i)\}_{i=1}^{N}$ its ROI proposal set. We use the public ROI annotations from SPRG~\cite{Hao2026SPRG}, where Qwen2.5-VL-3B provides coarse bounding boxes and semantic labels, and MedSAM~\citep{Ma2024MedSAM} generates fine-grained masks from these boxes. We treat $\mathcal{R}$ as proposal-level candidate evidence rather than complete annotations, since masks and labels may be approximate. A frozen MLLM $P_{\theta}$ is evaluated under either a closed-ended context $x_{\mathrm{ce}}=(q,\mathcal{C})$ or an open-ended report-generation context $x_{\mathrm{oe}}=q_{\mathrm{rep}}$. Given prefix $y_{<t}$ and task type $T\in\{\mathrm{ce: close-ended},\mathrm{oe: open-ended}\}$, Med-GraphCURE calibrates the next-token distribution using only $(I,x_T,\mathcal{R},y_{<t})$, without updating $\theta$.

\begin{equation}
\begin{gathered}
(I,x_T,\mathcal{R})
\xrightarrow{\;\Omega\;}
\mathfrak{S}_{I,T}
=
\bigl(\mathcal{G},\mathcal{U}_T,
\mathcal{G}_c^T,\widetilde{x}_T,\mathcal{B}_T\bigr),\\[-0.1em]
p'_t(\cdot)
=
\mathcal{A}_{\mathrm{CURE}}
\bigl(P_\theta,\mathfrak{S}_{I,T},y_{<t}\bigr),
\qquad
\theta\ \mathrm{fixed}.
\end{gathered}
\label{eq:cure-skeleton}
\end{equation}

Here $\Omega$ constructs a deterministic evidence state, and $\mathcal{A}_{\mathrm{CURE}}$ performs inference-time calibration. The state contains the semantic-spatial graph $\mathcal{G}$, task-specific Medical Semantic Units (MSUs) $\mathcal{U}_T$, selected Evidence Core $\mathcal{G}_c^T$, graph-augmented text $\widetilde{x}_T$, and visual counterfactual branches $\mathcal{B}_T$. Thus, weak or empty evidence indicates insufficient proposal support rather than clinical absence.

\subsection{Semantic-Spatial Evidence Graph}
\label{subsec:roi-graph}

ROI labels indicate possible local content but do not encode spatial relations needed for laterality, location, overlap, or anatomical dependency. We therefore represent the proposal set as
\begin{equation}
\begin{gathered}
\mathcal{G}=(\mathcal{V},\mathcal{E}),\\
v_i=(b_i,m_i,l_i,s_i,p_i),\\
e_{ij}=(r_{ij},w_{ij})
=f_{\mathrm{rel}}(b_i,b_j,m_i,m_j),
\end{gathered}
\label{eq:graph-state}
\end{equation}
where $s_i$ is a normalized role, such as anatomy, finding, device, or generic region, and $p_i$ stores center, area, aspect ratio, and coarse image partition. The relation $r_{ij}$ comes from a spatial vocabulary, including overlap, containment, adjacency, and relative position, and $w_{ij}$ measures relation strength from distance, overlap, containment, and relative scale. The semantic-spatial evidence graph serves as a structured evidence interface: nodes localize candidate ROI support, while edges preserve spatial constraints for downstream retrieval and counterfactual testing.

\subsection{Compact Evidence Core Selection}
\label{subsec:evidence-core}

The full graph may contain irrelevant regions and noisy labels. Med-GraphCURE therefore retrieves a compact Evidence Core matched to the current semantic demand. The task context is first parsed into MSUs. Each unit is $u=(e_u,a_u,r_u)$, where $e_u$ is a medical entity, $a_u$ contains visual attributes, and $r_u$ contains optional spatial or inter-region relations:
\begin{equation}
\mathcal{U}_{T}=
\begin{cases}
\Phi(q)\cup
\displaystyle\bigcup_{c\in\mathcal{C}}\Phi(q,c),
&T=\mathrm{ce},\\[0.4em]
\{\Phi(l_i,s_i,p_i)\mid
s_i\in\mathcal{S}_{\mathrm{rep}}\},
&T=\mathrm{oe}.
\end{cases}
\label{eq:task-units}
\end{equation}
Closed-ended retrieval uses both the question and candidate answers, while open-ended retrieval focuses on reportable finding and device proposals.

For each node, Med-GraphCURE computes a five-term evidence vector and task-conditioned relevance score:
\begin{equation}
\begin{gathered}
\mathbf{f}_T(v_i,\mathcal{U}_T)
=
\bigl[
S_{\mathrm{sem}},
S_{\mathrm{spa}},
S_{\mathrm{mask}},
S_{\mathrm{area}},
S_{\mathrm{type}}
\bigr]^{\top},\\
\eta_T(v_i)
=
\mathbf{w}_T^{\top}
\mathbf{f}_T(v_i,\mathcal{U}_T).
\end{gathered}
\label{eq:core-score}
\end{equation}
$S_{\mathrm{sem}}$ measures lexical agreement with MSU entities; $S_{\mathrm{spa}}$ checks requested position or relation; $S_{\mathrm{mask}}$ and $S_{\mathrm{area}}$ measure mask-level and box-level support; and $S_{\mathrm{type}}$ checks role compatibility. The nonnegative weight vector $\mathbf{w}_T$ is fixed for each task family.

\begin{equation}
\begin{gathered}
\mathcal{V}_{c}^{T}
=
\operatorname{TopK}_{v_i\in\mathcal{V}}
\{\eta_T(v_i)\mid\eta_T(v_i)\geq\tau_T\},\\
\mathcal{G}_{c}^{T}
=
\mathcal{G}[\mathcal{V}_{c}^{T}],\\
\kappa_T
=
\operatorname{clip}_{[0,1]}
\left(
\frac{\sum_{d\in\mathcal{D}_T}\omega_dR_d(\mathcal{G})}
{\sum_{d\in\mathcal{D}_T}\omega_d}
\right).
\end{gathered}
\label{eq:core-and-readiness}
\end{equation}
The top-$K$ budget keeps the intervention local, and $\tau_T$ filters weak evidence before forming the induced core. The readiness score $\kappa_T$ measures whether the full graph contains task-required descriptors, such as laterality, count, position, or inter-region relations. Low readiness attenuates the later confidence-gated calibration rather than forcing a negative prediction from missing or unreliable ROI support.

\subsection{Dual-View Evidence Projection}
\label{subsec:dual-projection}

The Evidence Core is projected into language and image space. The textual view serializes selected roles, locations, and relations as candidate evidence:
\begin{equation}
\widetilde{x}_T=
\mathcal{T}(\mathcal{G}_c^T)\oplus x_T,
\label{eq:graph-prompt}
\end{equation}
where $\mathcal{T}$ is graph-to-text serialization and $\oplus$ denotes concatenation with the original task context. The serialized graph is presented as evidence to verify, not clinical text to copy.

The visual view constructs counterfactual branches from the same core:
\begin{equation}
\begin{array}{ll}
I^{\mathrm{exp}}=I, &
I^{\mathrm{rm}}=\mathcal{M}_{\mathrm{rm}}(I,\mathcal{G}_c^T),\\[0.2em]
I^{\mathrm{only}}=\mathcal{M}_{\mathrm{only}}(I,\mathcal{G}_c^T), &
I^{\mathrm{shuf}}=\Pi(I,\mathcal{G}_c^T),
\end{array}
\label{eq:visual-fiber}
\end{equation}
where $I^{\mathrm{rm}}$ removes the core regions, $I^{\mathrm{only}}$ keeps only them, and $I^{\mathrm{shuf}}$ perturbs their spatial arrangement while preserving local appearance. These branches test visual necessity, local sufficiency, and spatial-structure sensitivity.

For candidate token $z$, the branch distribution fiber is
\begin{equation}
\begin{gathered}
\mathbf{p}_t(z)
=
\bigl[
p_t^{\mathrm{exp}}(z),
p_t^{\mathrm{rm}}(z),
p_t^{\mathrm{only}}(z),
p_t^{\mathrm{shuf}}(z)
\bigr],\\
p_t^b(z)
=
P_\theta
\bigl(z\mid I^b,\widetilde{x}_T,y_{<t}\bigr),
\end{gathered}
\label{eq:branch-fiber}
\end{equation}
where all branches share the same textual condition and generated prefix.

\subsection{Confidence-Gated Counterfactual Calibration}
\label{subsec:counterfactual-calibration}

Counterfactual decoding at every step is costly and may perturb ordinary language. Med-GraphCURE therefore gates calibration by token risk. During generation, a deterministic parser tracks the claim state over $y_{<t}$. Let $\Delta\mathcal{U}_t$ be newly introduced MSUs, $\Delta H_t$ the increase in entity-type uncertainty, $B_t$ an answer-entry indicator, $\mathcal{K}_t$ the intact-branch top-$k$ set, and $\mathcal{Z}_{\mathrm{med}}$ a fixed medical-spatial vocabulary:
\begin{equation}
\begin{gathered}
a_t
=
\lambda_e\mathbb{I}[\Delta\mathcal{U}_t\neq\varnothing]
+\lambda_h[\Delta H_t]_{+}
+\lambda_bB_t,\\
\chi_t
=
\mathbb{I}[\mathcal{G}_c^T\neq\varnothing]
\mathbb{I}[a_t\geq\tau_a]
\mathbb{I}[\mathcal{K}_t\cap
\mathcal{Z}_{\mathrm{med}}\neq\varnothing]
\mathbb{I}[n_t<M],\\
g_t
=
\chi_t
\operatorname{clip}_{[0,1]}(a_t)
\operatorname{clip}_{[0,1]}(\kappa_T).
\end{gathered}
\label{eq:gate}
\end{equation}
Here $a_t$ is the token risk score, $\chi_t$ the binary trigger, and $g_t$ the calibration strength. Calibration is activated only for medically relevant candidates when graph evidence is available and sufficiently ready.

The branch fiber defines three evidence signals:
\begin{equation}
\begin{gathered}
R_{\mathrm{rm}}(z)
=
\mathbb{I}
\bigl[
p_t^{\mathrm{rm}}(z)
\geq
\alpha p_t^{\mathrm{exp}}(z)
\bigr],\\
N_t(z)
=
\operatorname{clip}
\bigl(
\ell_t^{\mathrm{exp}}(z)
-\ell_t^{\mathrm{rm}}(z),
-c_{\ell},c_{\ell}
\bigr),\\
D_t(z)
=
\operatorname{clip}
\bigl(
\ell_t^{\mathrm{only}}(z)
-\ell_t^{\mathrm{shuf}}(z),
-c_{\ell},c_{\ell}
\bigr).
\end{gathered}
\label{eq:evidence-signals}
\end{equation}
$R_{\mathrm{rm}}$ captures removal-invariant predictions, $N_t$ measures dependence on selected regions, and $D_t$ measures preference for the intact core over the spatially perturbed control.

The final calibrated logit is
\begin{equation}
\begin{gathered}
\ell'_t(z)
=
\ell_t^{\mathrm{exp}}(z)
+g_t\Delta_t(z),\\
\Delta_t(z)
=
-\beta_{\mathrm{rm}}R_{\mathrm{rm}}(z)
+\beta_{\mathrm{nec}}N_t(z)
+\beta_{\mathrm{str}}D_t(z).
\end{gathered}
\label{eq:calibrated-logit}
\end{equation}
This rule penalizes removal-invariant candidates, rewards candidates dependent on selected regions, and adds structure-sensitive support only when gated. The coefficients $\beta_{\mathrm{rm}}$, $\beta_{\mathrm{nec}}$, and $\beta_{\mathrm{str}}$ are nonnegative calibration weights. Calibration is restricted to $z\in\mathcal{K}_t$ and at most $M$ triggers.

\begin{table*}[!t]
\centering
\normalsize
\setlength{\tabcolsep}{1.7pt}
\label{tab:closed_ended_llavamed}
\begin{tabular}{c|ccccc|ccccc|ccccc|ccccc}
\toprule
\multirow[c]{2}{*}[-0.8ex]{\textbf{Method}}
& \multicolumn{5}{c|}{\textbf{SLAKE}}
& \multicolumn{5}{c|}{\textbf{VQA-RAD}}
& \multicolumn{5}{c|}{\textbf{IU-Xray}}
& \multicolumn{5}{c}{\textbf{MIMIC-CXR}} \\
\cmidrule(lr){2-6}
\cmidrule(lr){7-11}
\cmidrule(lr){12-16}
\cmidrule(lr){17-21}
& A & M & S & R & Acc
& A & M & S & R & Acc
& A & M & S & R & Acc
& A & M & S & R & Acc \\
\midrule
Original & 61.0 & 38.5 & 52.8 & 45.9 & 50.2 & 64.7 & 38.7 & 51.4 & 54.7 & 51.6 & 89.2 & 66.1 & 74.7 & 88.5 & 77.2 & 82.8 & 39.0 & 68.1 & 84.7 & 68.9 \\
VCD      & 62.9 & 35.9 & 53.5 & 49.2 & 50.8 & 64.9 & 39.6 & 52.7 & 53.4 & 52.2 & 87.6 & 66.1 & 77.6 & 92.3 & 79.1 & 82.1 & 43.5 & 67.6 & 84.7 & 69.1 \\
DoLa     & 61.0 & 38.3 & 53.5 & 46.2 & 50.4 & 65.6 & 39.1 & 48.2 & 52.8 & 50.3 & 88.4 & 72.1 & 70.3 & 94.9 & 74.8 & 85.0 & 41.5 & 68.2 & 86.1 & 69.8 \\
OPERA    & 62.2 & 37.7 & 51.3 & 49.2 & 50.4 & 65.2 & 39.3 & 52.8 & 54.1 & 52.4 & 87.3 & 72.7 & 76.8 & 89.7 & 79.0 & 84.5 & 45.1 & 69.3 & 86.8 & 70.9 \\
AVISC    & 63.4 & 34.3 & 50.7 & 47.7 & 49.4 & 64.7 & 38.3 & 49.1 & 52.2 & 50.2 & 82.6 & 68.5 & 64.4 & 96.2 & 69.4 & 82.8 & 44.4 & 61.6 & 85.2 & 65.8 \\
M3ID     & 56.9 & 36.9 & 50.9 & 43.7 & 47.7 & 62.5 & 38.3 & 50.1 & 51.3 & 50.0 & 88.9 & 72.1 & 65.6 & 89.7 & 71.4 & 81.2 & 40.1 & 61.4 & 81.7 & 64.5 \\
DAMRO    & 59.8 & 37.5 & 49.1 & 44.8 & 48.3 & 64.0 & 38.5 & 48.5 & 51.6 & 49.8 & 84.7 & 69.1 & 62.3 & 89.7 & 68.1 & 82.4 & 41.0 & 61.5 & 84.0 & 65.2 \\
PAI      & 62.4 & 38.0 & 53.5 & 46.6 & 50.8 & 65.9 & 38.9 & 52.3 & 51.9 & 51.9 & 88.9 & 67.3 & 76.2 & 94.9 & 78.6 & 85.0 & 42.2 & 68.6 & 85.6 & 70.1 \\
\midrule
Text-side   & 66.8 & 39.8 & 67.9 & 50.3 & 57.3 & 64.9 & 40.4 & 51.5 & 54.9 & 52.2 & 89.7 & 68.5 & 77.2 & 93.4 & 79.5 & 84.0 & 41.7 & 70.7 & 85.4 & 71.0 \\
Vision-side & 67.8 & 38.2 & 57.0 & 49.1 & 53.7 & 66.0 & 39.8 & 51.7 & 54.0 & 52.2 & 90.0 & 67.3 & 77.1 & 93.6 & 79.3 & 84.3 & 41.0 & 67.5 & 84.2 & 69.0 \\
Joint       & 66.1 & 37.2 & 62.2 & 52.8 & 55.2 & 64.5 & 38.5 & 51.1 & 56.0 & 51.7 & 89.7 & 71.5 & 76.1 & 93.6 & 78.9 & 82.3 & 41.0 & 68.5 & 86.5 & 69.5 \\
Routing     & 67.8 & 39.8 & 67.9 & 52.8 & 58.1 & 66.0 & 40.4 & 51.5 & 56.0 & 52.6 & 90.0 & 68.5 & 77.2 & 93.6 & 79.5 & 84.3 & 41.7 & 70.7 & 86.5 & 71.3 \\
\midrule
\textbf{Med-GraphCURE} & \textbf{70.2} & \textbf{48.6} & 67.7 & \textbf{65.4} & \textbf{63.1}
& \textbf{67.8} & 40.2 & \textbf{54.5} & \textbf{67.4} & \textbf{55.9}
& \textbf{93.1} & 69.7 & \textbf{86.4} & \textbf{96.2} & \textbf{86.7}
& 84.3 & 43.2 & \textbf{74.7} & \textbf{87.5} & \textbf{73.9} \\
\bottomrule
\end{tabular}
\caption{Closed-ended results using LLaVA-Med-1.5-7B. Values are accuracy under the MedHEval categories (A, M, S, and R) and overall Acc. Text-side and Vision-side indicate ROI evidence injection from the textual and visual sides, respectively, Joint uses both interventions simultaneously, and Routing selects the intervention branch according to predefined question/task types.}
\label{tab:closed-main}
\end{table*}

\begin{table*}[t]
\centering
\setlength{\tabcolsep}{3.5pt}
\renewcommand{\arraystretch}{1.15}
{\normalsize
\begin{tabular}{c|cccccccc|ccc|c}
\toprule
\raisebox{4.92pt}{\textbf{Metric}} 
& \raisebox{4.92pt}{\textbf{Original}} & \raisebox{4.92pt}{\textbf{VCD}} & \raisebox{4.92pt}{\textbf{DoLa}} & \raisebox{4.92pt}{\textbf{OPERA}} & \raisebox{4.92pt}{\textbf{AVISC}} & \raisebox{4.92pt}{\textbf{M3ID}} & \raisebox{4.92pt}{\textbf{DAMRO}} & \raisebox{4.92pt}{\textbf{PAI}} 
& \shortstack{\textbf{Text-}\\\textbf{side}} & \shortstack{\textbf{Vision-}\\\textbf{side}} & \raisebox{4.92pt}{\textbf{Joint}} & \shortstack{\textbf{Med-}\\\textbf{GraphCURE}} \\
\midrule
CHAIR\textcolor{red}{$\downarrow$}   & 19.7 & 21.1 & 23.9 & 21.0 & 19.2 & 18.2 & 18.3 & 24.1 & 17.5 & 12.8 & 17.5 & \textbf{11.9} \\
CheXbert\textcolor{red}{$\uparrow$} & 18.4 & 17.9 & 20.5 & 18.6 & 16.1 & 18.8 & 18.1 & \textbf{23.1} & 18.9 & 19.1 & 19.1 & 17.5 \\
RadGraph\textcolor{red}{$\uparrow$} & 5.0  & 5.2  & 7.5  & 5.0  & 4.1  & 4.0  & 5.0  & 9.1  & 6.2  & 6.4  & 6.3  & \textbf{10.2} \\
RaTEScore\textcolor{red}{$\uparrow$}& 39.5 & 39.8 & 39.1 & 41.4 & 40.3 & 38.9 & 39.9 & 37.9 & 44.2 & 44.1 & 43.9 & \textbf{50.8} \\
\bottomrule
\end{tabular}}
\caption{Open-ended report generation on MIMIC-CXR with LLaVA-Med-1.5-7B. All four official metrics are reported.}
\label{tab:open-main}
\end{table*}

\begin{figure*}[!t]
\centering
\includegraphics[width=\textwidth]{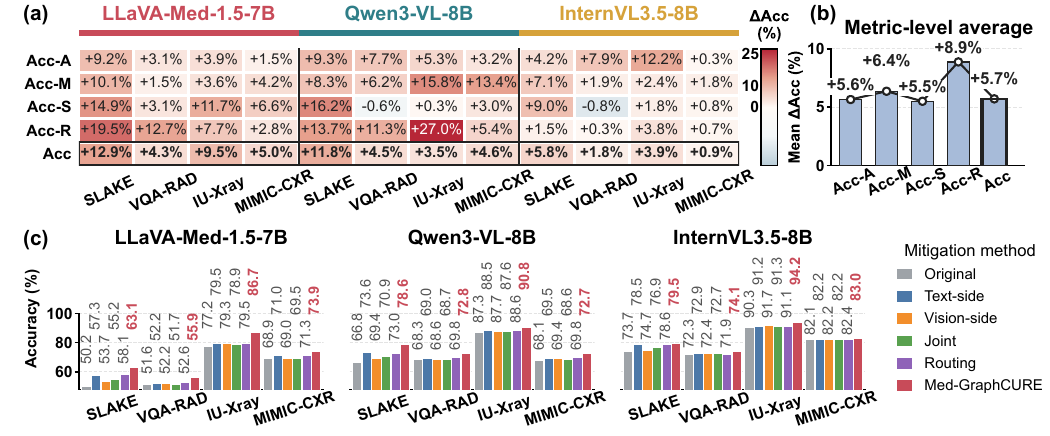}
\caption{Cross-backbone generalization on closed-ended tasks.
Figure~\ref{fig:cross_backbone_close_ended}(a) Absolute accuracy gains of Med-GraphCURE over original MLLMs across three backbones and four datasets.
Figure~\ref{fig:cross_backbone_close_ended}(b) Average gains by answer category.
Figure~\ref{fig:cross_backbone_close_ended}(c) Overall accuracy comparison with mitigation baselines, where Med-GraphCURE performs best across backbones and datasets.}
\label{fig:cross_backbone_close_ended}

\includegraphics[width=0.9\textwidth]{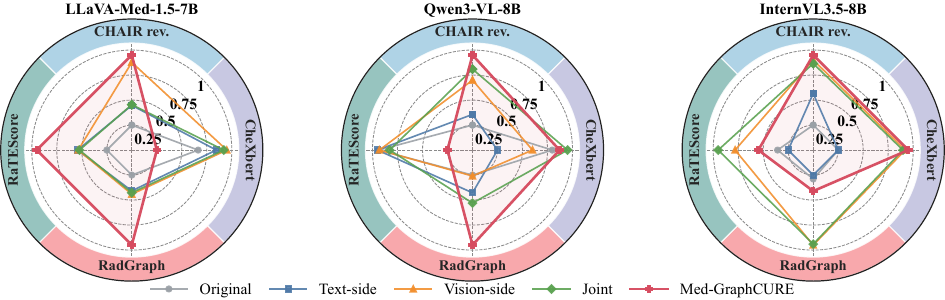}
\caption{Radar plots  five mitigation strategies across three MLLM backbones on MIMIC-CXR for open-ended tasks. CHAIR is direction-reversed so that larger radial values consistently indicate better performance. Scores are direction-aligned and normalized within each backbone for visual comparison.}
\label{fig:cross_backbone_open_ended}
\end{figure*}

\section{Experimental Configuration}
\label{sec:setup}

\subsection{Datasets}
We evaluate both closed-ended medical visual question answering and open-ended radiology report generation. The closed-ended evaluation uses SLAKE \citep{liu2021slake}, VQA-RAD \citep{lau2018vqarad}, IU-Xray \citep{demner2016iu}, and MIMIC-CXR \citep{johnson2019mimiccxr}, covering anatomical, measurement, symptom, and radiological questions. The open-ended evaluation uses the MIMIC-CXR report-generation split, where the model produces free-form findings from chest radiographs. We follow the official MedHEval splits and evaluation protocol \citep{Chang2025MedHEval}.

\subsection{Evaluation Metrics}
We report overall and category-wise accuracy for anatomical, measurement, symptom, and radiological-feature questions. For report generation, CHAIR measures hallucinated clinical entities; CheXbert, RadGraph, and RaTEScore assess clinical content and report agreement.

\subsection{Implementation Details}
Primary results use LLaVA-Med-1.5-7B~\citep{llavamed2023}. All methods share identical examples, base prompts, ROI inputs, generation budgets, and official MedHEval evaluation scripts. Closed-ended results average three independent runs. Baselines include the original backbone; VCD~\citep{Leng2024VisualContrastiveDecoding}, DoLa~\citep{Chuang2024DoLa}, OPERA~\citep{Huang2024OPERA}, AVISC~\citep{Woo2025AttentionalVisionCalibration}, M3ID~\citep{Favero2024VisualInformationGrounding}, DAMRO~\citep{Gong2024DAMRO}, and PAI~\citep{Liu2024PayingMoreAttentionToImage}; and four ROI-interface variants (Text-side, Vision-side, Joint, and Routing)~\citep{Hao2026SPRG}. For Qwen3-VL-8B and InternVL3.5-8B~\citep{Bai2025Qwen3VL,Wang2025InternVL35}, only native visual encoding and conversation formatting change; graph construction, Evidence Core selection, counterfactual calibration, and evaluation remain fixed.

\section{Experiments}
\label{sec:experiments}

\subsection{Main Results}
\label{subsec:main-results}

\begin{figure*}[t]
\centering
\includegraphics[width=\textwidth]{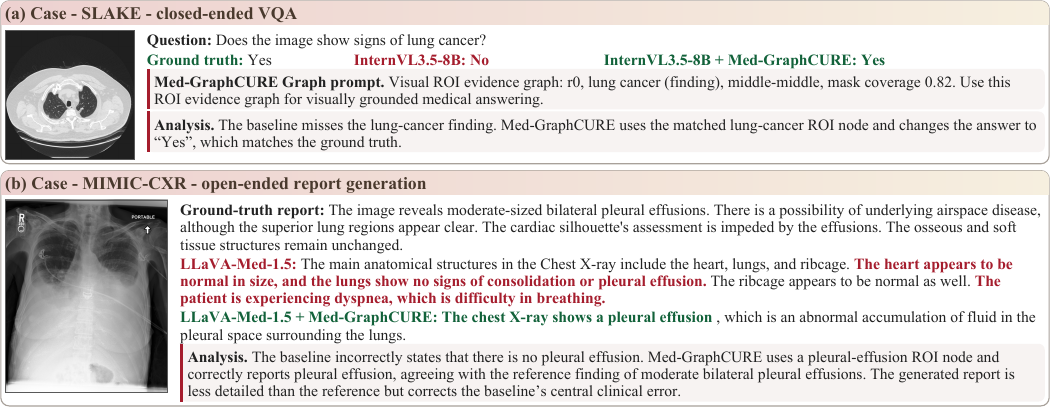}
\caption{Qualitative comparison between outputs from the original MLLM and Med-GraphCURE. Panel (a) shows a closed-ended correction, while panel (b) shows an open-ended report correction. Red marks incorrect or unsupported content, and green marks reference-aligned output.}
\label{fig:qualitative-comparison}
\end{figure*}

\begin{figure*}[t]
\centering
\includegraphics[width=\textwidth]{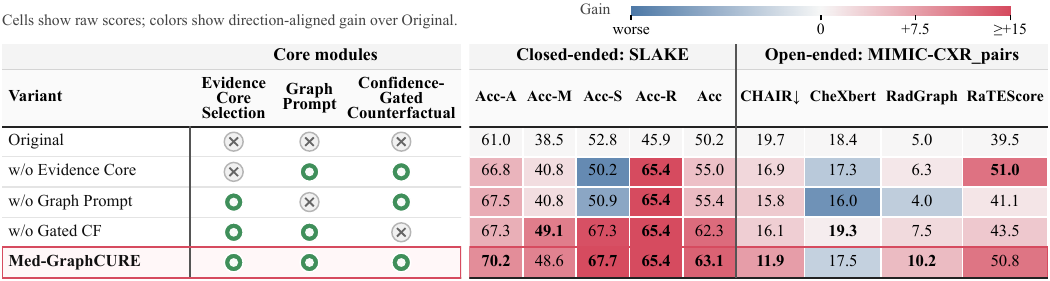}
\caption{Component ablation on SLAKE and MIMIC-CXR using LLaVA-Med-1.5-7B. The left block shows whether Evidence Core Selection, Graph Prompt, and Confidence-Gated Counterfactual decoding are enabled.}
\label{fig:core_module_ablation}
\end{figure*}

\subsubsection{Closed-Ended Medical VQA Results} Table~\ref{tab:closed-main} shows that Med-GraphCURE achieves the highest overall accuracy on all four datasets, with macro-average accuracy of $69.9\%$ versus $62.0\%$ for Original and $65.4\%$ for Routing. It also ranks first or ties for first in 11 of 16 category-specific comparisons.

\subsubsection{Open-Ended Report Generation Results} As shown in Table~\ref{tab:open-main}, Med-GraphCURE attains the lowest CHAIR on MIMIC-CXR, reducing it from $19.7\%$ to $11.9\%$. It also improves RadGraph from $5.0\%$ to $10.2\%$ and RaTEScore from $39.5\%$ to $50.8\%$, exceeding the strongest competing scores by $1.1\%$ and $6.6\%$. CheXbert decreases by $0.9$ percentage points, with PAI remaining best on this metric.

\subsubsection{Main-result Summary} Med-GraphCURE improves closed-ended accuracy and reduces open-ended hallucination within a unified framework.

\subsection{Analysis and Discussion}
\label{subsec:analysis}

\subsubsection{Cross-Backbone Generalization}

Across the three backbones in Figure~\ref{fig:cross_backbone_close_ended}, Med-GraphCURE improves overall accuracy by $5.7$ percentage points on average and performs best in every backbone--benchmark pair. As shown in Figure~\ref{fig:cross_backbone_open_ended}, on open-ended MIMIC-CXR, it achieves the lowest CHAIR for all backbones, with additional gains in RadGraph and RaTEScore on LLaVA-Med-1.5, RadGraph on Qwen3-VL, and CheXbert on InternVL3.5.

\takeaway{Med-GraphCURE improves closed-ended accuracy and consistently lowers open-ended hallucination across three model families.}

\subsubsection{Qualitative Case Studies}

Figure~\ref{fig:qualitative-comparison} illustrates corrections across backbones and task formats. Med-GraphCURE corrects missed findings in closed-ended VQA and recovers pleural effusion in report generation while avoiding the baseline's unsupported statements.

\subsubsection{Component Ablation}

Figure~\ref{fig:core_module_ablation} shows that the full model raises SLAKE accuracy from $50.2\%$ to $63.1\%$ ($+12.9$ percentage points), including gains on Acc-A ($61.0\%\rightarrow70.2\%$) and Acc-S ($52.8\%\rightarrow67.7\%$). Removing Evidence Core Selection or Graph Prompt lowers accuracy to $55.0\%$ and $55.4\%$, confirming the value of compact retrieval and graph-text projection. Disabling Confidence-Gated Counterfactual decoding retains $62.3\%$ accuracy but weakens the closed--open balance. On MIMIC-CXR, Med-GraphCURE reduces CHAIR from $19.7\%$ to $11.9\%$, while improving RadGraph from $5.0\%$ to $10.2\%$ and RaTEScore from $39.5\%$ to $50.8\%$.

\begin{table}[t]
\centering
\normalsize
\begin{tabular*}{\columnwidth}{@{\extracolsep{\fill}}ccc@{}}
\toprule
\textbf{Perturbed Term} & \textbf{Setting} & \textbf{Acc (\%)} \\
\midrule
-- & Full Evidence Core & 55.9 \\
\emph{completeness} & Drop 20\% ROI nodes & 54.9 \\
$S_{\mathrm{sem}}$ & w/o ROI semantic label & 53.8 \\
$S_{\mathrm{spa}}, S_{\mathrm{area}}$ & Jitter bbox by 10\% & 55.2 \\
$S_{\mathrm{mask}}$ & w/o mask coverage & 55.4 \\
\bottomrule
\end{tabular*}
\caption{Evidence component sensitivity on VQA-RAD with
LLaVA-Med-1.5-7B. We perturb one component at a time
and report overall closed-ended accuracy.}
\label{tab:roi_component_sensitivity}
\end{table}

\takeaway{Evidence Core Selection and Graph Prompt aid closed-ended correction, while Confidence-Gated Counterfactual decoding boosts open-ended hallucination control.}

\subsubsection{Evidence Component Sensitivity and Robustness}

Table~\ref{tab:roi_component_sensitivity} shows that removing ROI semantic labels causes the largest drop, from $55.9\%$ to $53.8\%$ ($-2.1$ percentage points), making $S_{\mathrm{sem}}$ the most sensitive term. Dropping $20\%$ of nodes, jittering boxes by $10\%$, and removing mask coverage reduce accuracy by $1.0\%$, $0.7\%$, and $0.5\%$, respectively, confirming complementary contributions from proposal completeness, spatial localization, and regional support.

\begin{table}[t]
\centering
\normalsize
\setlength{\tabcolsep}{1.7pt}
\renewcommand{\arraystretch}{1.08}
\begin{tabular}{cccccc}
\toprule
\textbf{Method}
& \textbf{Acc}
& \begin{tabular}[c]{@{}c@{}}
  \textbf{Mean}\\
  \textbf{sec}
  \end{tabular}
& \begin{tabular}[c]{@{}c@{}}
  \textbf{P95}\\
  \textbf{sec}
  \end{tabular}
& \begin{tabular}[c]{@{}c@{}}
  \textbf{Trigger}\\
  \textbf{Rate}
  \end{tabular}
& \begin{tabular}[c]{@{}c@{}}
  \textbf{Mean}\\
  \textbf{Triggers}
  \end{tabular} \\
\midrule
VCD
& 50.8 & 42.545 & 83.288 & 100.00\% & -- \\
Med-GraphCURE
& 63.1 & 3.481 & 7.754 & 47.70\% & 0.66 \\
\bottomrule
\end{tabular}
\caption{Inference efficiency and trigger statistics.
Mean/P95 sec denote average and 95th-percentile latency per sample.
VCD is always-on, so causal trigger counts are not applicable.}
\label{tab:efficiency_trigger}
\end{table}

\takeaway{Semantic ROI reliability plays a central role in Evidence Core selection, while proposal completeness, spatial localization, and mask coverage add robustness.}

\subsubsection{Trigger-Gated Inference Efficiency}
As shown in Table~\ref{tab:efficiency_trigger}, compared with VCD, Med-GraphCURE improves SLAKE accuracy by $12.3$ percentage points and reduces mean and P95 latency by factors of $12.2$ and $10.7$, respectively. Calibration is triggered for only $47.70\%$ of samples, averaging $0.66$ triggers per sample.

\takeaway{The trigger gate of Med-GraphCURE converts counterfactual calibration from an always-on procedure into a sparse intervention, substantially improving accuracy while substantially reducing inference cost.}

\section{Conclusion}
\label{sec:conclusion}
We presented Med-GraphCURE, a training-free framework for mitigating medical MLLM hallucinations through compact, graph-guided ROI evidence. It constructs a semantic-spatial evidence graph, retrieves a task-conditioned Evidence Core, and projects the same core into a graph prompt and visual counterfactual branches for confidence-gated calibration. Experiments on four closed-ended benchmarks and open-ended MIMIC-CXR generation show improved task accuracy and reduced hallucination across multiple MLLM backbones, while ablations and efficiency analysis support the value of compact evidence selection and sparse intervention. Med-GraphCURE treats detector proposals as candidate rather than complete clinical evidence; extending the framework to more reliable proposal sources and broader clinical generation settings is an important direction for future work.

\noindent\textbf{Limitations.} Med-GraphCURE explicitly selects and calibrates proposal-level ROI evidence rather than treating all detected regions as equally reliable. Clinical utility requires further validation across institutions, patient populations, imaging modalities, and prospective workflows.

\section*{Acknowledgements}
The work was supported by the National Key R\&D Program of China under Grant 2025YFE0216500, the Major Program of National Natural Science Foundation of China under Grant 62595802, the Foundation for Outstanding Research Groups of Hubei Province of China under Grant 2025AFA012, the 111 Project on Computational Intelligence and Intelligent Control under Grant B18024, and the Open Research Fund of the State Key Laboratory of AI Safety under Grant No.~202507.

\bibliography{aaai2027}


\clearpage
\onecolumn
\raggedbottom
\appendix
\section{Appendix}
\label{sec:appendix}

\setcounter{table}{0}
\renewcommand{\thetable}{A\arabic{table}}
\setcounter{figure}{0}
\renewcommand{\thefigure}{A\arabic{figure}}

\subsection{Cross-Backbone Results}
\label{app:cross-backbone-results}

Tables~\ref{tab:app-closed-cross-backbone-slake-vqarad}, ~\ref{tab:app-closed-cross-backbone-iu-mimic}, and~\ref{tab:app-open-cross-backbone-mimic} provide the detailed values behind the cross-backbone analysis in the main text. Across LLaVA-Med-1.5-7B, Qwen3-VL-8B, and InternVL3.5-8B, we keep the same ROI graph construction, Evidence Core selection, graph prompt, and counterfactual calibration, changing only the backbone-specific visual encoding and conversation format. These detailed results support the main claim that compact ROI evidence provides a reusable interface for hallucination mitigation, while the final content-quality profile still depends on the underlying generator.

\begin{table}[h!]
\centering
\scriptsize
\setlength{\tabcolsep}{4.2pt}
\renewcommand{\arraystretch}{1.10}
\resizebox{0.96\textwidth}{!}{%
\begin{tabular}{ll|ccccc|ccccc}
\toprule
\multirow{2}{*}{\textbf{MLLM}} & \multirow{2}{*}{\textbf{Mitigation}}
& \multicolumn{5}{c|}{\textbf{SLAKE}}
& \multicolumn{5}{c}{\textbf{VQA-RAD}} \\
\cmidrule(lr){3-7}\cmidrule(lr){8-12}
& & \textbf{Acc-A} & \textbf{Acc-M} & \textbf{Acc-S} & \textbf{Acc-R} & \textbf{Acc}
& \textbf{Acc-A} & \textbf{Acc-M} & \textbf{Acc-S} & \textbf{Acc-R} & \textbf{Acc} \\
\midrule
\multirow{6}{*}{LLaVA-Med-1.5-7B}
& Original      & 61.0 & 38.5 & 52.8 & 45.9 & 50.2 & 64.7 & 38.7 & 51.4 & 54.7 & 51.6 \\
& Text-side     & 66.8 & 39.8 & 67.9 & 50.3 & 57.3 & 64.9 & 40.4 & 51.5 & 54.9 & 52.2 \\
& Vision-side   & 67.8 & 38.2 & 57.0 & 49.1 & 53.7 & 66.0 & 39.8 & 51.7 & 54.0 & 52.2 \\
& Joint         & 66.1 & 37.2 & 62.2 & 52.8 & 55.2 & 64.5 & 38.5 & 51.1 & 56.0 & 51.7 \\
& Routing       & 67.8 & 39.8 & 67.9 & 52.8 & 58.1 & 66.0 & 40.4 & 51.7 & 56.0 & 52.6 \\
& Med-GraphCURE & \textbf{70.2} & \textbf{48.6} & 67.7 & \textbf{65.4} & \textbf{63.1} & \textbf{67.8} & 40.2 & \textbf{54.5} & \textbf{67.4} & \textbf{55.9} \\
\midrule
\multirow{6}{*}{Qwen3-VL-8B}
& Original      & 75.7 & 60.7 & 59.8 & 73.4 & 66.8 & 70.6 & 62.5 & 69.4 & 70.9 & 68.3 \\
& Text-side     & 81.6 & 63.8 & 72.5 & 77.1 & 73.6 & 72.3 & 66.1 & 69.0 & 69.1 & 69.0 \\
& Vision-side   & 83.0 & 61.9 & 61.8 & 72.3 & 69.4 & 72.8 & 64.0 & 67.8 & 72.2 & 68.6 \\
& Joint         & 76.2 & 62.2 & 72.7 & 71.9 & 70.9 & 69.7 & 63.6 & 69.3 & 73.4 & 68.7 \\
& Routing       & 83.0 & 63.8 & 72.5 & 71.9 & 73.0 & 72.8 & 66.1 & 69.0 & 73.4 & 69.8 \\
& Med-GraphCURE & \textbf{85.0} & \textbf{69.0} & \textbf{76.0} & \textbf{87.1} & \textbf{78.6} & \textbf{78.3} & \textbf{68.7} & 68.8 & \textbf{82.2} & \textbf{72.8} \\
\midrule
\multirow{6}{*}{InternVL3.5-8B}
& Original      & 79.1 & 61.4 & 70.5 & 87.8 & 73.7 & 74.2 & 67.9 & 70.3 & 81.6 & 72.3 \\
& Text-side     & 81.6 & 66.4 & 79.9 & 88.6 & 78.5 & 78.8 & 66.9 & 70.2 & 81.0 & 72.9 \\
& Vision-side   & 82.3 & 62.2 & 70.1 & 88.6 & 74.7 & 74.0 & 67.7 & 70.7 & 81.6 & 72.4 \\
& Joint         & 80.4 & 64.0 & 78.0 & 88.2 & 76.9 & 76.9 & 67.7 & 70.3 & 80.7 & 72.7 \\
& Routing       & 82.3 & 66.4 & 79.9 & 88.2 & 78.6 & 74.0 & 66.9 & 70.2 & 80.7 & 71.9 \\
& Med-GraphCURE & \textbf{83.3} & \textbf{68.5} & 79.5 & \textbf{89.3} & \textbf{79.5} & \textbf{82.1} & \textbf{69.8} & 69.5 & \textbf{81.9} & \textbf{74.1} \\
\bottomrule
\end{tabular}%
}
\caption{Detailed closed-ended cross-backbone analysis on SLAKE and VQA-RAD. We report Acc-A, Acc-M, Acc-S, Acc-R, and overall Acc; higher is better. Best values within each MLLM block are bolded.}
\label{tab:app-closed-cross-backbone-slake-vqarad}
\end{table}

\begin{table}[H]
\centering
\scriptsize
\setlength{\tabcolsep}{4.2pt}
\renewcommand{\arraystretch}{1.10}
\resizebox{0.96\textwidth}{!}{%
\begin{tabular}{ll|ccccc|ccccc}
\toprule
\multirow{2}{*}{\textbf{MLLM}} & \multirow{2}{*}{\textbf{Mitigation}}
& \multicolumn{5}{c|}{\textbf{IU-Xray}}
& \multicolumn{5}{c}{\textbf{MIMIC-CXR}} \\
\cmidrule(lr){3-7}\cmidrule(lr){8-12}
& & \textbf{Acc-A} & \textbf{Acc-M} & \textbf{Acc-S} & \textbf{Acc-R} & \textbf{Acc}
& \textbf{Acc-A} & \textbf{Acc-M} & \textbf{Acc-S} & \textbf{Acc-R} & \textbf{Acc} \\
\midrule
\multirow{6}{*}{LLaVA-Med-1.5-7B}
& Original      & 89.2 & 66.1 & 74.7 & 88.5 & 77.2 & 82.8 & 39.0 & 68.1 & 84.7 & 68.9 \\
& Text-side     & 89.7 & 68.5 & 77.2 & 93.4 & 79.5 & 84.0 & 41.7 & 70.7 & 85.4 & 71.0 \\
& Vision-side   & 90.0 & 67.3 & 77.1 & 93.6 & 79.3 & \textbf{84.3} & 41.0 & 67.5 & 84.2 & 69.0 \\
& Joint         & 89.7 & \textbf{71.5} & 76.1 & 93.6 & 78.9 & 82.3 & 41.0 & 68.5 & 86.5 & 69.5 \\
& Routing       & 90.0 & \textbf{71.5} & 77.2 & 93.6 & 79.8 & \textbf{84.3} & 41.7 & 70.7 & 86.5 & 71.3 \\
& Med-GraphCURE & \textbf{93.1} & 69.7 & \textbf{86.4} & \textbf{96.2} & \textbf{86.7} & \textbf{84.3} & \textbf{43.2} & \textbf{74.7} & \textbf{87.5} & \textbf{73.9} \\
\midrule
\multirow{6}{*}{Qwen3-VL-8B}
& Original      & 90.5 & 61.2 & 90.5 & 69.2 & 87.3 & 68.4 & 41.5 & 70.6 & 82.8 & 68.1 \\
& Text-side     & 91.8 & 63.6 & \textbf{91.4} & 73.1 & 88.5 & 68.9 & 45.5 & 71.9 & 83.3 & 69.5 \\
& Vision-side   & 92.1 & 66.1 & 89.9 & 73.1 & 87.7 & 69.4 & 41.3 & 70.6 & 84.0 & 69.4 \\
& Joint         & 91.3 & 64.2 & 90.1 & 74.4 & 87.6 & 69.6 & 44.8 & 70.0 & 85.2 & 68.6 \\
& Routing       & 92.1 & 63.6 & \textbf{91.4} & 74.4 & 88.6 & 69.4 & 45.5 & 71.9 & 85.2 & 69.8 \\
& Med-GraphCURE & \textbf{95.8} & \textbf{77.0} & 90.8 & \textbf{96.2} & \textbf{90.8} & \textbf{71.6} & \textbf{54.9} & \textbf{73.6} & \textbf{88.2} & \textbf{72.7} \\
\midrule
\multirow{6}{*}{InternVL3.5-8B}
& Original      & 85.2 & 80.0 & 92.7 & 94.9 & 90.3 & 89.9 & 71.1 & 80.0 & 93.5 & 82.1 \\
& Text-side     & 86.3 & 80.0 & 93.5 & 97.4 & 91.2 & 89.9 & 72.4 & 80.0 & 92.1 & 82.2 \\
& Vision-side   & 86.0 & 81.2 & 94.1 & 97.4 & 91.7 & 90.0 & 70.6 & 80.1 & 93.5 & 82.2 \\
& Joint         & 85.8 & \textbf{82.4} & 93.5 & 97.4 & 91.3 & 89.0 & 72.0 & 79.9 & 94.0 & 82.2 \\
& Routing       & 86.0 & 80.0 & 93.5 & 97.4 & 91.1 & 90.0 & 72.4 & 80.0 & 94.0 & 82.4 \\
& Med-GraphCURE & \textbf{97.4} & \textbf{82.4} & \textbf{94.5} & \textbf{98.7} & \textbf{94.2} & \textbf{90.2} & \textbf{72.9} & \textbf{80.8} & \textbf{94.2} & \textbf{83.0} \\
\bottomrule
\end{tabular}%
}
\caption{Detailed closed-ended cross-backbone analysis on IU-Xray and MIMIC-CXR. We report Acc-A, Acc-M, Acc-S, Acc-R, and overall Acc; higher is better. Best values within each MLLM block are bolded.}
\label{tab:app-closed-cross-backbone-iu-mimic}
\end{table}

\begin{table}[H]
\centering
\scriptsize
\setlength{\tabcolsep}{8.0pt}
\renewcommand{\arraystretch}{1.10}
\resizebox{0.72\textwidth}{!}{%
\begin{tabular}{ll|cccc}
\toprule
\textbf{MLLM} & \textbf{Mitigation}
& \textbf{CHAIR}$\downarrow$ & \textbf{CheXbert}$\uparrow$ & \textbf{RadGraph}$\uparrow$ & \textbf{RaTEScore}$\uparrow$ \\
\midrule
\multirow{5}{*}{LLaVA-Med-1.5-7B}
& Original      & 19.7 & 18.4 & 5.0 & 39.5 \\
& Text-side     & 17.5 & 18.9 & 6.2 & 44.2 \\
& Vision-side   & 12.8 & \textbf{19.1} & 6.4 & 44.1 \\
& Joint         & 17.5 & \textbf{19.1} & 6.3 & 43.9 \\
& Med-GraphCURE & \textbf{11.9} & 17.5 & \textbf{10.2} & \textbf{50.8} \\
\midrule
\multirow{5}{*}{Qwen3-VL-8B}
& Original      & 12.8 & 23.7 & 8.7 & 50.9 \\
& Text-side     & 12.5 & 22.1 & 8.8 & \textbf{51.0} \\
& Vision-side   & 11.6 & 23.1 & 8.7 & 50.8 \\
& Joint         & 11.3 & \textbf{24.1} & 9.0 & 50.0 \\
& Med-GraphCURE & \textbf{10.9} & 23.9 & \textbf{9.4} & 45.1 \\
\midrule
\multirow{5}{*}{InternVL3.5-8B}
& Original      & 9.8 & 27.4 & 12.6 & 51.1 \\
& Text-side     & 9.2 & 27.3 & 12.4 & 50.8 \\
& Vision-side   & 8.5 & 33.3 & \textbf{16.0} & 52.4 \\
& Joint         & 8.6 & 33.1 & \textbf{16.0} & \textbf{52.9} \\
& Med-GraphCURE & \textbf{8.4} & \textbf{33.6} & 13.3 & 51.7 \\
\bottomrule
\end{tabular}%
}
\caption{Detailed open-ended cross-backbone analysis on MIMIC-CXR. CHAIR is better when lower, while CheXbert, RadGraph, and RaTEScore are better when higher. Best values within each MLLM block are bolded.}
\label{tab:app-open-cross-backbone-mimic}
\end{table}

Table~\ref{tab:core_module_ablation} expands the main ablation by aligning closed-ended and open-ended behavior under the same three-module view. This pattern supports the design choice that compact evidence retrieval, graph-text projection, and sparse visual counterfactual calibration are complementary rather than interchangeable.

\begin{table*}[t]
\centering
\scriptsize
\setlength{\tabcolsep}{4.2pt}
\renewcommand{\arraystretch}{1.10}
\resizebox{\textwidth}{!}{%
\begin{tabular}{ccc|ccccc|cccc}
\toprule
\textbf{Evidence Core} & \textbf{Graph Prompt} & \textbf{Confidence-Gated}
& \multicolumn{5}{c|}{\textbf{SLAKE}}
& \multicolumn{4}{c}{\textbf{MIMIC-CXR pairs}} \\
\textbf{Selection} & & \textbf{Counterfactual}
& \textbf{Acc-A} & \textbf{Acc-M} & \textbf{Acc-S} & \textbf{Acc-R} & \textbf{Acc}
& \textbf{CHAIR} & \textbf{CheXbert} & \textbf{RadGraph} & \textbf{RaTEScore} \\
\midrule
$\times$ & $\times$ & $\times$ & 61.0 & 38.5 & 52.8 & 45.9 & 50.2 & 19.7 & 18.4 & 5.0 & 39.5 \\
$\times$ & $\checkmark$ & $\checkmark$ & 66.8 & 40.8 & 50.2 & 65.4 & 55.0 & 16.9 & 17.3 & 6.3 & 51.0 \\
$\checkmark$ & $\times$ & $\checkmark$ & 67.5 & 40.8 & 50.9 & 65.4 & 55.4 & 15.8 & 16.0 & 4.0 & 41.1 \\
$\checkmark$ & $\checkmark$ & $\times$ & 67.3 & 49.1 & 67.3 & 65.4 & 62.3 & 16.1 & 19.3 & 7.5 & 43.5 \\
$\checkmark$ & $\checkmark$ & $\checkmark$ & 70.2 & 48.6 & 67.7 & 65.4 & 63.1 & 11.9 & 17.5 & 10.2 & 50.8 \\
\bottomrule
\end{tabular}%
}
\caption{Core module ablation on SLAKE and MIMIC-CXR pairs. SLAKE reports
closed-ended accuracy, while MIMIC-CXR pairs reports open-ended hallucination
and semantic consistency metrics.}
\label{tab:core_module_ablation}
\end{table*}

\subsection{Evidence Core Scoring Parameters}
\label{app:evidence-core-scoring}

For open-ended report generation, we use the same fixed Evidence Core scoring rule as in closed-ended VQA, but without candidate-answer conditioning. The weights follow a reliability hierarchy rather than being learned from validation data: semantic agreement is assigned the largest weight, spatial compatibility receives the second largest weight, and box extent and mask coverage are used as auxiliary regional reliability cues. Concretely, the base weights follow
$S_{\mathrm{sem}}:S_{\mathrm{spa}}:S_{\mathrm{area}}:S_{\mathrm{mask}} =6:3:2:1$, implemented as $0.48$, $0.24$, $0.16$, and $0.08$, respectively. This design prioritizes clinically meaningful ROI semantics while still using spatial layout and regional support to avoid selecting semantically plausible but visually weak evidence. The role prior $S_{\mathrm{type}}$ is added as a bounded task-dependent offset, so it can break ties among plausible regions without dominating the semantic-spatial evidence score. The experiments about Evidence Component Sensitivity and Robustness supports the reliability hierarchy used in our fixed Evidence Core scoring rule.

\subsection{Qualitative Case Studies}
\label{app:qualitative-case-studies}

\begin{figure}[t]
\centering
\includegraphics[width=0.96\textwidth]{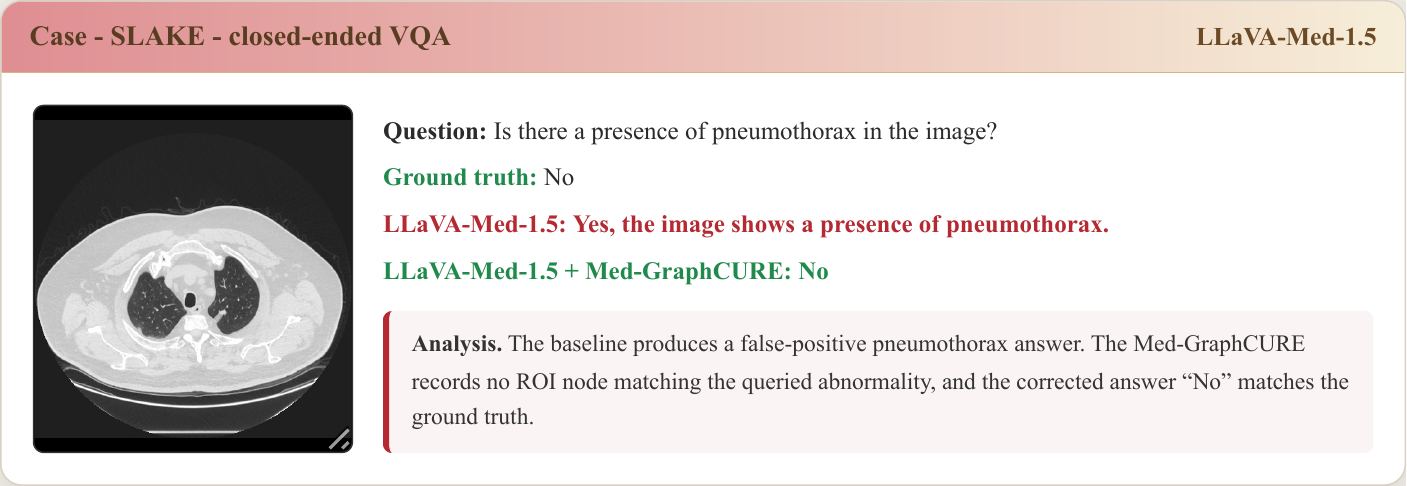}
\par\smallskip
\textbf{(a)} SLAKE closed-ended VQA.
\par\medskip
\includegraphics[width=0.96\textwidth]{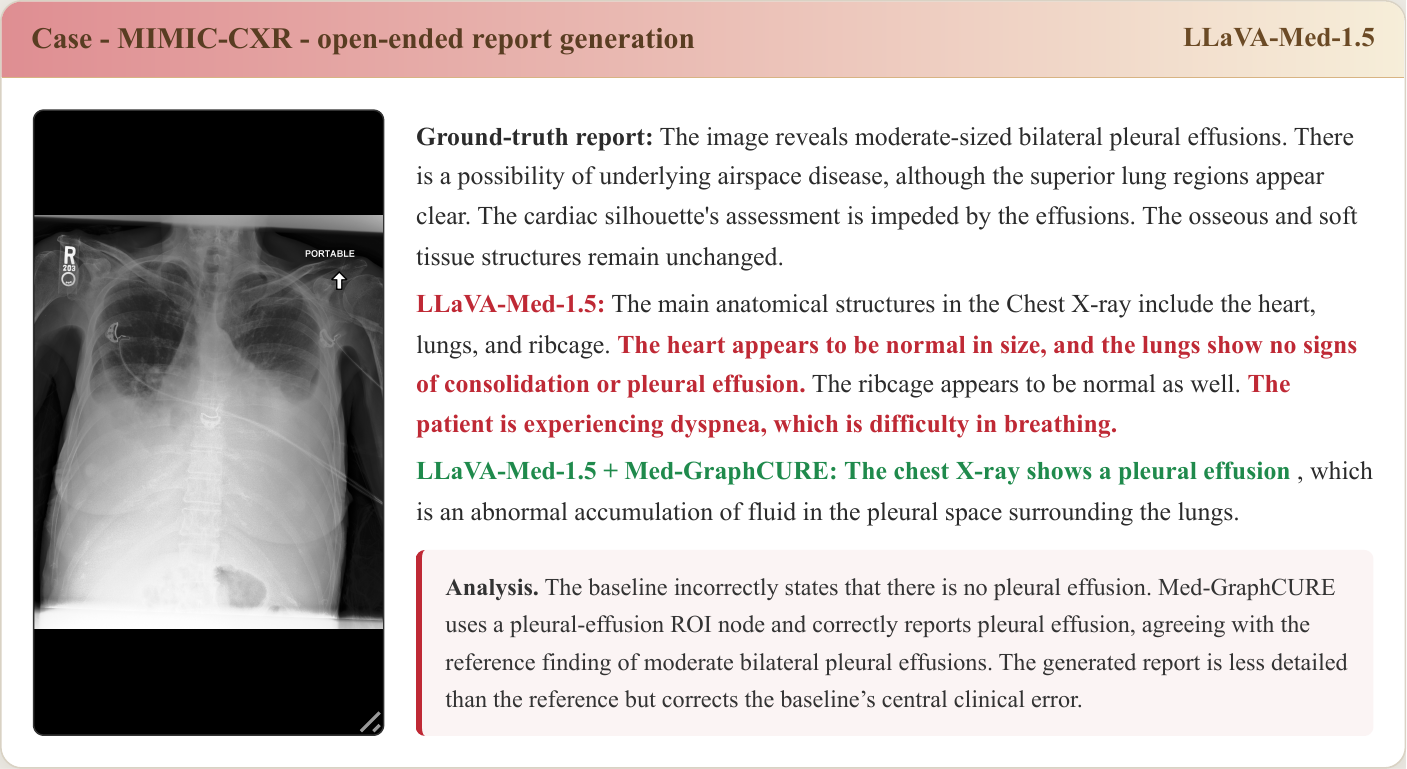}
\par\smallskip
\textbf{(b)} MIMIC-CXR open-ended report generation.
\caption{Qualitative results for LLaVA-Med-1.5-7B. (a) The baseline produces a false-positive pneumothorax answer, whereas Med-GraphCURE corrects it to match the ground truth. (b) The baseline incorrectly denies pleural effusion, whereas Med-GraphCURE recovers the reference-supported finding.}
\label{fig:app-qualitative-llava}
\end{figure}

\begin{figure}[t]
\centering
\includegraphics[width=0.96\textwidth]{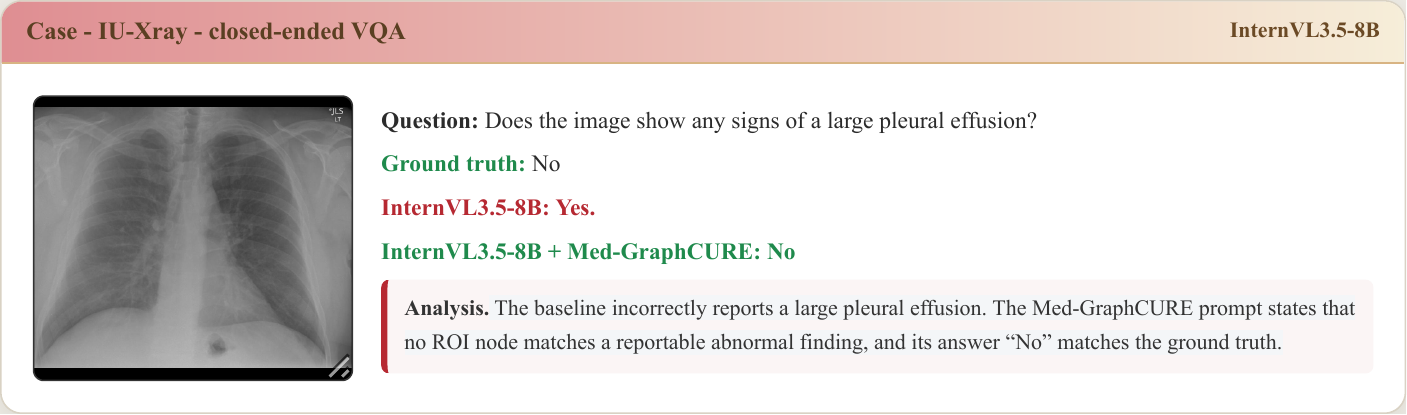}
\par\smallskip
\textbf{(a)} IU-Xray closed-ended VQA.
\par\medskip
\includegraphics[width=0.96\textwidth]{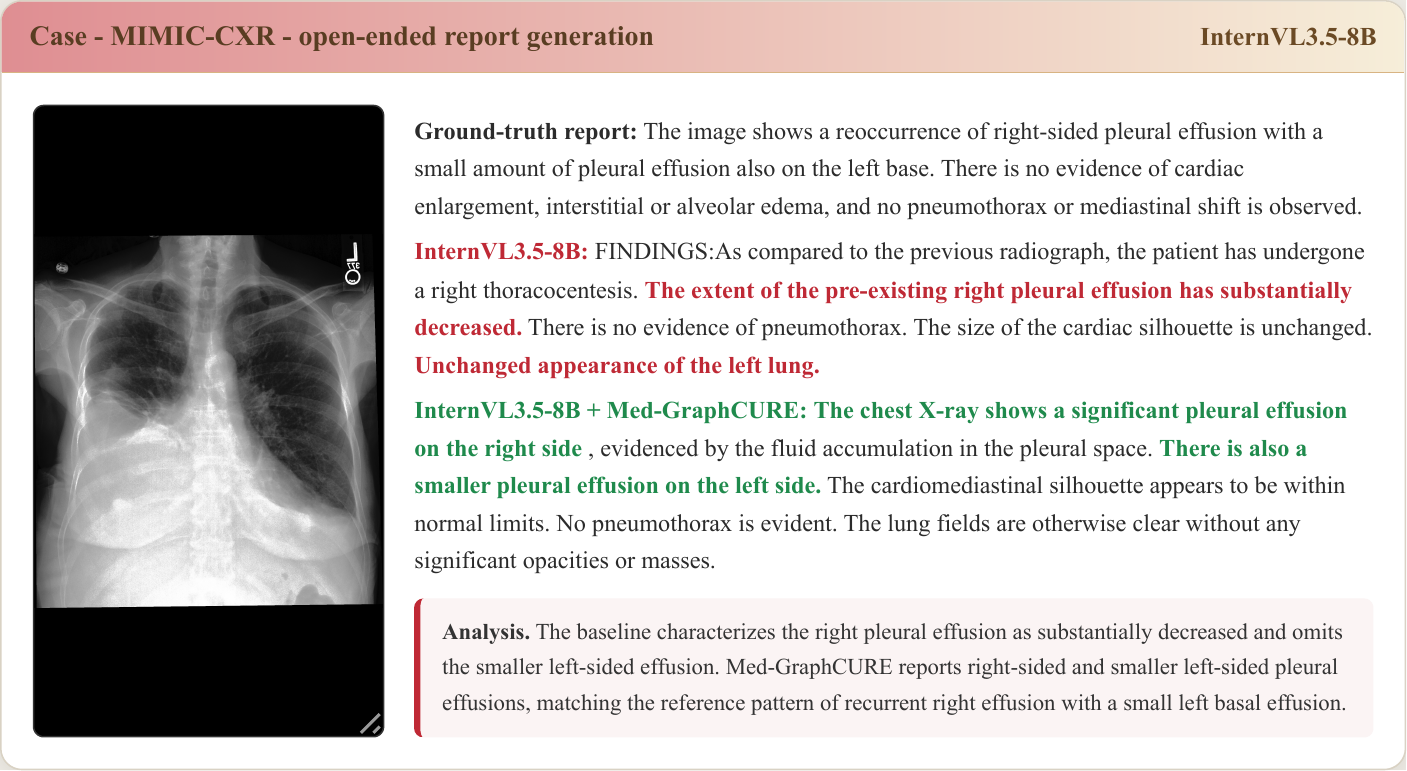}
\par\smallskip
\textbf{(b)} MIMIC-CXR open-ended report generation.
\caption{Qualitative results for InternVL3.5-8B. (a) The baseline incorrectly reports a large pleural effusion, whereas Med-GraphCURE returns the ground-truth answer. (b) Med-GraphCURE recovers the recurrent right-sided pleural effusion and the smaller left-sided effusion that are incompletely described by the baseline.}
\label{fig:app-qualitative-internvl}
\end{figure}

\begin{figure}[t]
\centering
\includegraphics[width=0.96\textwidth]{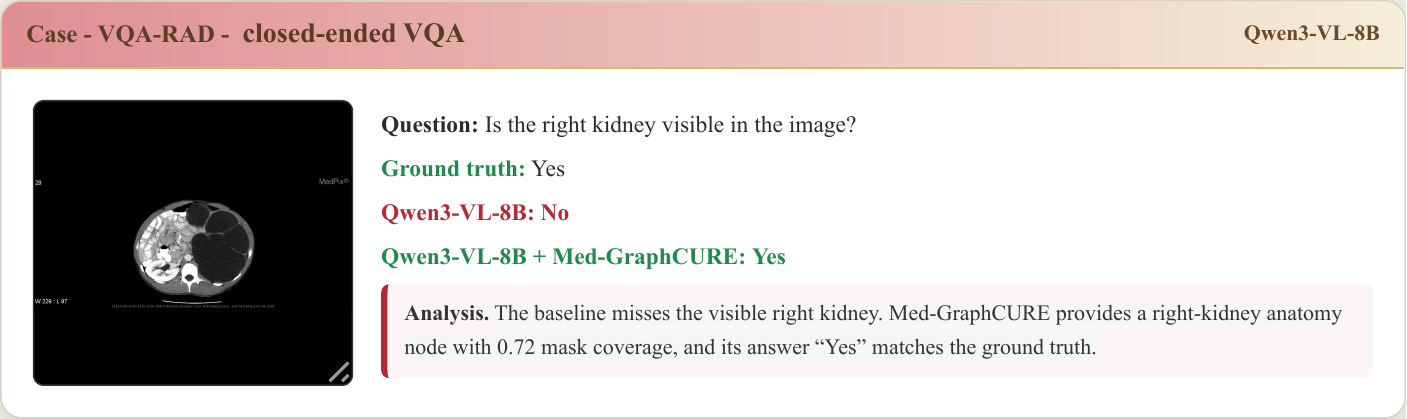}
\par\smallskip
\textbf{(a)} VQA-RAD closed-ended VQA.
\par\medskip
\includegraphics[width=0.96\textwidth]{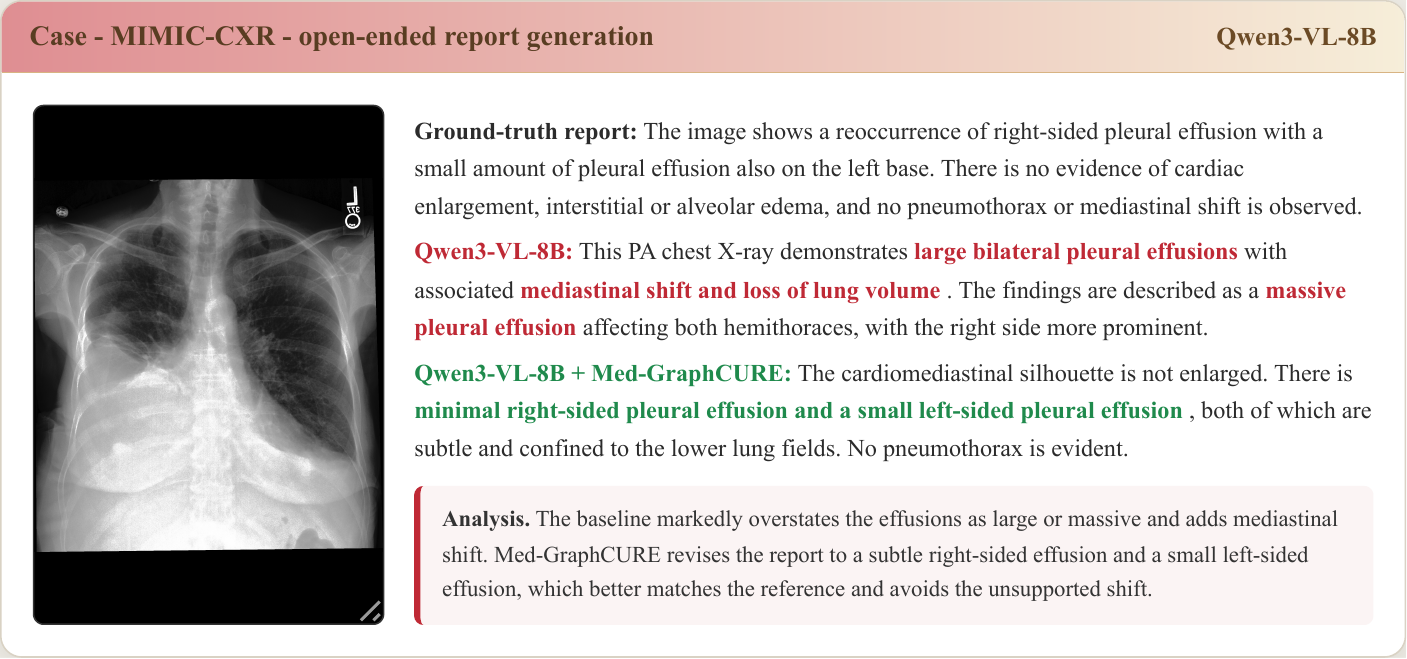}
\par\smallskip
\textbf{(b)} MIMIC-CXR open-ended report generation.
\caption{Qualitative results for Qwen3-VL-8B. (a) The baseline misses the visible right kidney, whereas Med-GraphCURE corrects the answer using the matched anatomical evidence. (b) The baseline overstates the pleural effusions and adds unsupported mediastinal shift, whereas Med-GraphCURE produces a more reference-aligned report.}
\label{fig:app-qualitative-qwen}
\end{figure}

Figures~\ref{fig:app-qualitative-llava}, ~\ref{fig:app-qualitative-internvl}, and ~\ref{fig:app-qualitative-qwen} compare the original backbone outputs with the corresponding Med-GraphCURE outputs on closed-ended VQA and open-ended report generation. Red text marks incorrect, contradicted, or unsupported content, whereas green text marks reference-aligned or evidence-supported content.

\end{document}